\documentclass[10pt,twocolumn,letterpaper]{article}

\usepackage[pagenumbers]{cvpr}
\usepackage{booktabs}
\usepackage{colortbl}
\usepackage{needspace}

\usepackage{cuted} 
\usepackage{float}

\usepackage{currfile} 

\usepackage{caption} 

\usepackage{balance}

\normalfont

\definecolor{cvprblue}{rgb}{0.21,0.49,0.74}
\usepackage{url}
\usepackage[breaklinks,colorlinks,allcolors=cvprblue]{hyperref}

\title{TIVI: Internalizing Visual Inspection through \\ Tool-Guided Exploration for AI-Generated Image Detection}

\author{Yuting Wang$^{1,2}$ \quad Zixian Guo$^{1}$ \quad Hongxiang Jiang$^{2}$ \quad Qixiong Wang$^{2}$ \\
Xi Xiang$^{2}$ \quad Maofei Que$^{2}$ \quad Xiaolong Jiang$^{2}$ \quad Wangmeng Zuo$^{1}$\thanks{Corresponding author.} \\
$^{1}$Harbin Institute of Technology \quad $^{2}$Xiaohongshu}

\begin{document}
\maketitle
\raggedbottom
\abovedisplayskip=0.6\abovedisplayskip
\belowdisplayskip=0.6\belowdisplayskip
\abovedisplayshortskip=0.6\abovedisplayshortskip
\belowdisplayshortskip=0.6\belowdisplayshortskip
\begin{abstract}
As AI-generated images become increasingly realistic, reliable detection is becoming more challenging.
Existing detectors often rely on generator-specific artifacts, limiting their generalization to unseen generators.
Vision-language models (VLMs) offer broader visual-semantic understanding but can overlook subtle anomalies, while tool-augmented methods incur additional inference-time costs.
We propose \textbf{TIVI (Tool-guided Internalization of Visual Inspection)}, a framework that uses tool observations only during training to strengthen a VLM's ability to detect and interpret subtle visual cues independently.
TIVI probes which tools help correct base-model errors and rewards training trajectories that invoke the identified tools and yield correct predictions.
On difficult images where direct predictions repeatedly fail, these trajectories reveal details the model overlooks and guide it toward closer inspection and more accurate interpretation of visual evidence.
TIVI jointly trains direct and tool-assisted responses under a shared policy through dual-path GRPO while gradually decaying tool-specific incentives, encouraging the model to apply learned inspection abilities to direct judgments.
Across seven benchmarks, TIVI raises Qwen3.5-4B's averaged detection accuracy from 76.43\% to 84.60\%, compared with 77.7\% for the GRPO baseline.
Without tool calls, the trained model also corrects some errors that none of the six tools helped the base model resolve.
These results highlight the potential of VLMs for generalizable AI-generated image detection.
\end{abstract}

\section{Introduction}
\label{sec:intro}

Recent text-to-image models evolve rapidly, from Stable Diffusion \cite{rombach2022stable} and Midjourney \cite{midjourney2023} to Imagen 4 \cite{google2025imagen4} and gpt-image-2 \cite{openai2026gptimage2}, with steady advances in photorealism and generation at scale.
Newer models exhibit fewer obvious visual defects, rendering many previously effective forensic cues unreliable.
Human ability to discern generated content struggles to keep pace, as OpenFake \cite{livernoche2025openfake} reports 49\% human accuracy on images generated by Imagen 3 \cite{google2024imagen3}, close to random guessing, underscoring the need for reliable automated detection.
Existing detectors often expand artifact coverage by adding training samples from known generators. However, generator updates outpace data collection and model retraining, limiting generalization to unseen generators.
On our collected gpt-image-2 benchmark, most detectors fall below 60\% detection accuracy, demonstrating the need for detectors with stronger generalization, rather than merely fitting known fake distributions.

\begin{figure*}[!t]
\centering
\includegraphics[width=\textwidth]{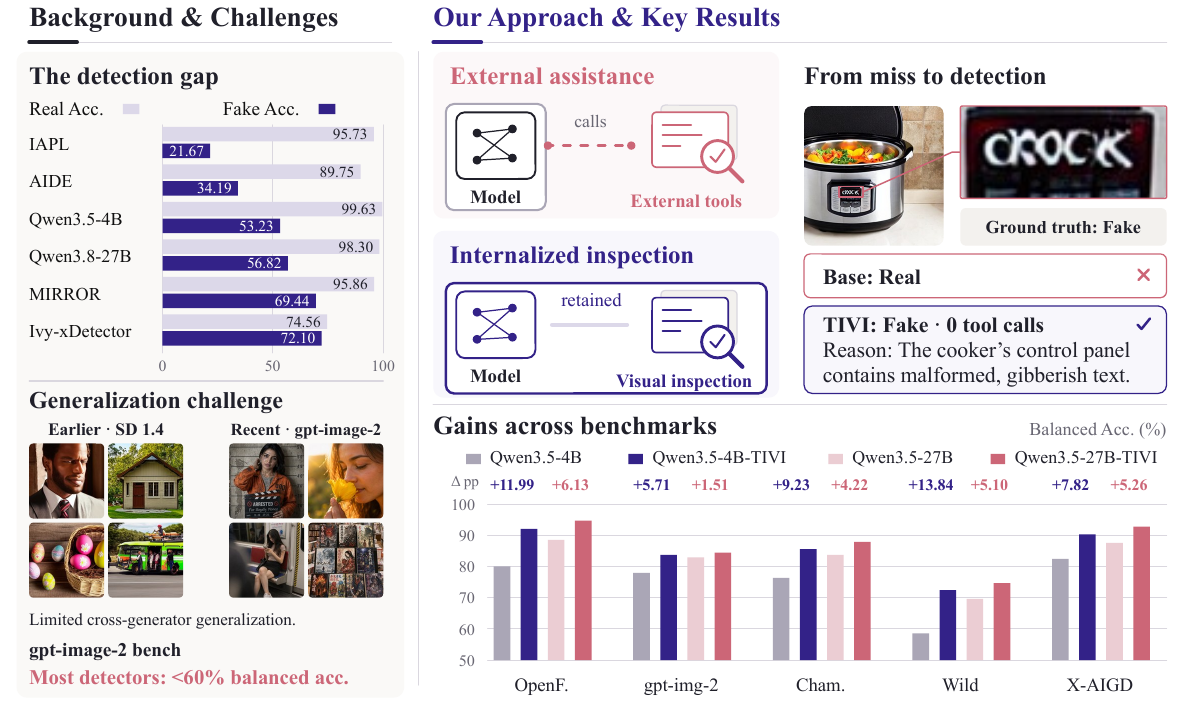}
\caption{Challenges in AI-generated image detection and an overview of TIVI.}
\vspace{-10pt}
\label{fig:overview}
\end{figure*}

Vision-language models (VLMs) pretrained at scale offer generalized visual-semantic knowledge and an alternative path toward detecting generated images.
However, direct authenticity classification with VLMs still suffers from false negatives on fake images, as the models overlook subtle visual anomalies. Qwen3.5-4B \cite{qwen2026qwen35} achieves 76.43\% averaged detection accuracy, with 99.63\% accuracy on real images but only 53.23\% on fake images.
Scaling the model does not consistently resolve this problem, as Qwen3.5-27B \cite{qwen2026qwen35} and Qwen3.8-27B \cite{qwen2026qwen38} remain limited to fake-class accuracies of 68.7\% and 56.8\%, respectively.
The large Real--Fake gap suggests that VLMs readily accept surface realism but do not actively seek evidence that would overturn their initial judgment.
Existing methods address this by wrapping off-the-shelf detectors as decision tools for VLMs to invoke and aggregate their labels or confidence scores, as in EvoGuard \cite{zhu2026evoguard}.
Although these methods can supplement the model's judgment, part of the detection capability remains in external detectors, requiring a tool stack and multi-turn interaction at inference time.
We study whether training-time tool assistance can improve the VLM's own detection ability after tool removal.

We propose TIVI (Tool-guided Internalization of Visual Inspection), which uses tool observations only during training to improve direct image detection.
TIVI uses six observational tools, including text analysis, depth estimation, and pose estimation, requiring neither access to tool parameters nor backpropagation through tools.
With no external input beyond the input image, the tools provide more detailed observations, making certain visual cues explicit through task-specific analysis. The observations are used as training evidence, not as proof sufficient to define ground truth.
TIVI enables the model to learn the valuable correction feedback obtained on difficult samples where direct prediction continuously fails because of overlooked visual cues.
For each sample misclassified by the base model (Base), TIVI records whether each tool observation helps correct the prediction. These sample--tool corrective signals guide training without using tool-observation tokens as supervision targets.
Training combines two response paths in GRPO \cite{shao2024deepseekmath}: direct answers without tools and tool-assisted answers. The tool-assisted path receives tool-specific rewards and penalties, and both paths receive the classification reward. Tool assistance provides successful trajectories on difficult samples where direct answers repeatedly fail.
The paths share model parameters, so learning signals from tool-assisted trajectories can influence the direct-answer policy, enabling inspection ability to transfer to the direct path.
Tool incentives then gradually decay to zero. The two paths then compete under the classification reward, and direct answering prevails as tool calls vanish. After training, the model generates a single response from the image, without a tool stack or multi-turn interaction.

We evaluate detection accuracy, cross-generator generalization, and correction without tool calls. TIVI improves both Qwen3.5 model scales across all seven benchmarks, reaching averaged detection accuracies of 84.60\% at 4B and 86.59\% at 27B. After tool removal, gains extend from known tool-corrected samples to those that none of the six single-tool probes corrected, supporting the transfer of learned inspection ability.

Our contributions are as follows:

\begin{enumerate}
    \item We introduce TIVI, a framework that internalizes tool-assisted visual inspection ability into VLMs for AI-generated image detection.
    \item We design a dual-path GRPO framework that leverages sample--tool corrective signals and decaying tool incentives to promote the transfer from tool-assisted inspection to direct prediction.
    \item The trained model not only improves on tool-corrected samples but also generalizes to samples that none of the single-tool probes corrected.
\end{enumerate}

\section{Related Work}
\label{sec:related}

\subsection{Generative Models and Detectors}
\label{sec:related-generative}

Images from early generators carried obvious low-level artifacts. Many detectors exploit such cues, including upsampling fingerprints in CNNSpot \cite{wang2020cnnspot}, frequency-domain features in FreqNet \cite{tan2024freqnet}, and texture residuals in NPR \cite{tan2024npr}. Image generation has since evolved from GANs to families spanning diffusion and autoregressive paradigms, such as GPT-Image \cite{openai2025gptimage1,openai2026gptimage2}, Imagen \cite{google2024imagen3,google2025imagen4}, Seedream \cite{bytedance2026seedream}, and Nano Banana \cite{google2026nanobanana}, with steadily improving fidelity.
Evaluation data for AI-generated image detection have expanded in parallel, from the million-scale paired GenImage \cite{zhu2023genimage} to multi-domain benchmarks built on modern generators such as X-AIGD \cite{xiao2026xaigd} and OpenFake \cite{livernoche2025openfake}.

As image quality improves and defects fade, recent detectors pursue cross-generator generalization.
Some learn transferable representations, such as the CLIP~\cite{radford2021clip} feature probe UnivFD \cite{ojha2023univfd}, the few-shot CLIP detectors of Cozzolino et al. \cite{cozzolino2024clip}, the frequency--semantic fusion of AIDE \cite{yan2025aide}, and the structure-preserving augmentation of SAFE \cite{li2025safe}. Others expand training-data coverage, as in GenImage and Community Forensics \cite{park2025communityforensics}.
MIRROR \cite{liu2026mirror} instead detects with reconstruction residuals against the real-image manifold.
However, artifact-level detection struggles on generators that leave few low-level artifacts and misses fakes whose flaws lie in object structure and semantic relations.

\subsection{Detection with Vision-Language Models}
\label{sec:related-detection}

With broad visual-semantic knowledge from large-scale pretraining, VLMs can classify image authenticity and explain the visual evidence in natural language. FakeVLM \cite{wen2025fakevlm} is fine-tuned on fine-grained artifact annotations generated by VLMs under manually designed prompts. SIDA \cite{huang2025sida}, FakeShield \cite{xu2025fakeshield}, and Ivy-Fake \cite{jiang2026ivyfake} also rely on large-scale explanation annotations. AIGI-Holmes \cite{zhou2025aigiholmes} adds preference alignment for explanations and fuses a visual expert with the MLLM at inference.
To reduce explanation-annotation costs, Ivy-xDetector \cite{jiang2026ivyfake} and FakeVLM-R1 \cite{zhu2026fakevlmr1} use GRPO \cite{shao2024deepseekmath} for detection. The latter incorporates manually specified physical rules and bidirectional argumentation templates.

Tool-augmented methods complement the VLM with external detectors or forensic tools at inference time. Building on the tool-calling paradigms of Toolformer \cite{schick2023toolformer} and ReAct \cite{yao2023react}, UniShield \cite{huang2026unishield}, EvoGuard \cite{zhu2026evoguard}, and FACT \cite{chen2026fact} train a VLM agent to select tools, analyze outputs, and integrate evidence across multiple turns. Their tool stacks typically pool off-the-shelf detectors and low-level signal analyses, such as frequency spectra, noise residuals, and compression statistics. The multi-turn calls incur additional computational cost at inference. Detection performance also depends substantially on the quality of the invoked tools.

\subsection{Training Methods for VLMs}
\label{sec:related-rl}

The VLM-based methods above differ widely in training, from reinforcement learning to distillation from teacher trajectories. GRPO \cite{shao2024deepseekmath} uses group-relative advantages without the critic required by PPO \cite{schulman2017proximal}. DeepSeek-R1 \cite{guo2025deepseekr1} demonstrated the value of verifiable rewards for reasoning. Visual-RFT \cite{liu2025visualrft} extended this approach to vision tasks, and Visual-ARFT \cite{liu2025visualarft} uses RL to train VLMs to use tools.
Distillation instead derives SFT supervision from teacher trajectories, whether direct VLM responses or agent trajectories that invoke tools. On-policy distillation (GKD \cite{agarwal2024gkd}, MiniLLM \cite{gu2024minillm}) further provides token-level teacher supervision on student self-sampled trajectories, denser than outcome rewards.

Unlike the methods above, TIVI uses noisy tool observations as intermediate evidence, not as supervision targets. Its GRPO training relies on ground-truth labels and sample--tool corrective signals. The trained model detects directly from the image, enabling fast inference without tools.

\section{Method}
\label{sec:method}

\begin{figure*}[!t]
\centering
\includegraphics[width=\textwidth]{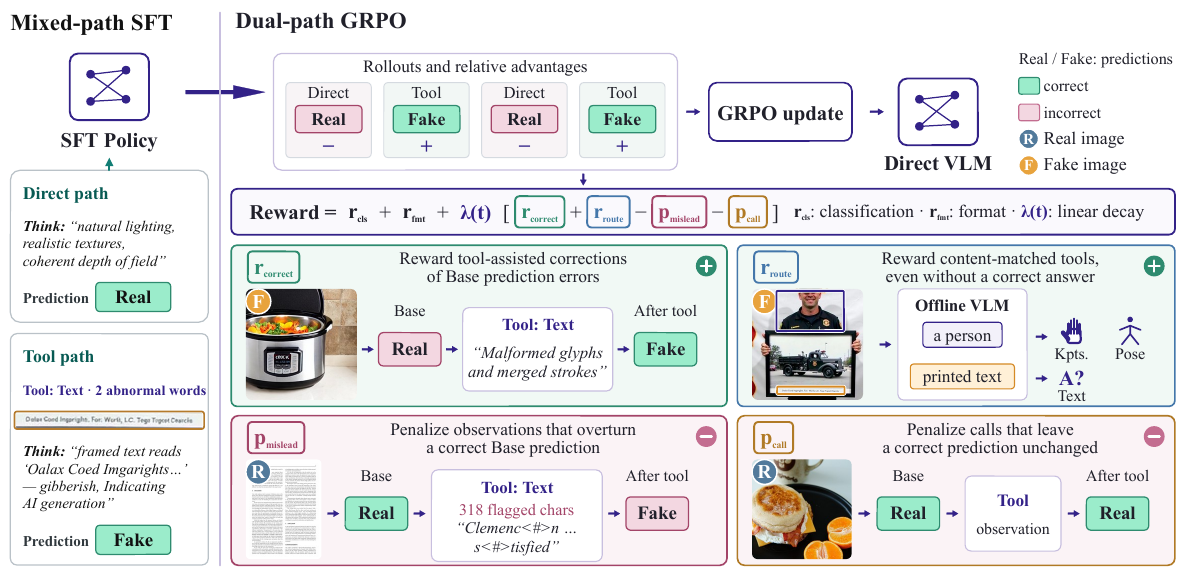}
\caption{Training pipeline of TIVI: mixed-path SFT warm-up followed by correction-guided dual-path GRPO. Green and pink indicate correct and incorrect predictions; R/F denote real and fake images.}
\vspace{-10pt}
\label{fig:pipeline}
\end{figure*}

\subsection{Observational Tools and Offline Probing}
\label{sec:tools-probing}

TIVI uses training-time tool assistance to learn a policy that detects fake images directly from the input.
The six tools are used only during training. They return different forms of visual or semantic observations and do not directly output an authenticity judgment. Their outputs are as follows:

\begin{itemize}
    \item Text analysis (TextPecker \cite{zhu2026textpecker}, Text) returns recognition results with anomaly flags, for checking garbled text, malformed characters, and layout errors.
    \item Depth estimation (Depth Anything V2 \cite{yang2024depthanythingv2}, Depth) returns a monocular depth map of the input image, for checking spatial structure, occlusion, and relative distance in the scene.
    \item Face and hand keypoint analysis (MediaPipe \cite{lugaresi2020mediapipe}, Kpts.) returns face and hand landmarks with geometric statistics, and renders an annotated image for checking facial proportions, finger counts, and connections.
    \item Pose estimation (DWPose \cite{yang2023dwpose}, Pose) returns body keypoints and skeleton connections, and renders an annotated image for checking limb orientation, joint positions, and connections.
    \item Frequency analysis (AIDE \cite{yan2025aide}, Freq.) returns frequency-anomaly scores based on visual and DCT features, and the model judges on its own from the visual evidence in the image.
    \item Semantic analysis (VLM, Sem.) uses a fixed VLM fine-tuned for semantic anomaly checking to analyze scenes, objects, and attribute relations in the image.
\end{itemize}

Outputs from all six tools serve as potentially noisy intermediate evidence, not reliable ground truth. For example, the text tool can make recognition errors on dense text or complex backgrounds, and keypoint and pose tools may return inaccurate structural information due to detection biases. On difficult samples that the model answers incorrectly on its own, these observations make cues such as text anomalies, spatial relations, and body structure explicit, potentially yielding correct trajectories.
The underlying cues can, in principle, be observed or computed from the original image. The model may therefore learn to perform these checks without tools.

Given an image $x$, its ground-truth label $y$, and the frozen Base model's prediction $b(x)$, TIVI records a corrective label $c(x,k)$ for each sample--tool pair.
These labels are produced by offline probing before training. For example, with Qwen3.5-4B, we try multiple tool-assisted strategies for each sample--tool pair, and the same procedure applies to the other Base models. We set $c(x,k)=1$ if Base answers incorrectly without tools ($b(x)\ne y$) but answers correctly with the observation from tool $k$.
If none of the attempted tool-assisted strategies corrects the answer, the label is 0.

Separately, we use offline VLM analysis to identify applicable tools for each image and record the results as routing labels $a(x,k)$. For example, the pose tool is applicable only when the image contains a person. We set $a(x,k)=1$ if tool $k$ is applicable to image $x$ and zero otherwise. These routing labels provide a weak prior for content-based tool selection during early training. When the policy calls a tool, the tool-specific rewards depend on both rollout outcomes and the two offline labels.

\subsection{Training Procedure}
\label{sec:training}

TIVI begins with a brief SFT warm start, followed by GRPO over two response paths: direct answers without tools and tool-assisted answers. Figure~\ref{fig:pipeline} illustrates the overall training pipeline. In our image-detection setting, Qwen Base models prompted with access to observational tools tend to favor tool-assisted responses over direct answers. Starting GRPO from Base therefore yields few direct-answer trajectories.

To this end, we mix successful responses with and without tool calls for SFT. Qwen3.5-4B Base generates direct responses without an agent prompt and single- and multi-tool responses with an agent prompt. We retain only trajectories with correct final labels, then use a common agent prompt as the training input while preserving the generated answers, reasons, and calling steps. Responses without calls form the direct path, while single- and multi-tool responses form the tool-assisted path. These self-generated responses remain close to Base's original policy distribution. Mixed SFT teaches both response modes together with the JSON format and tool-calling protocol.

The resulting shared policy supports both response modes, allowing GRPO to sample different paths for the same image. If GRPO used only the direct path, all rollouts in a group on a difficult sample could be incorrect. In that case, their classification rewards would be identical, providing no discriminative group-relative classification advantage. The tool-assisted path can still produce correct trajectories, creating outcome and reward differences for group-relative learning.

We then apply GRPO. For a rollout $\tau$ at training step $t$, the total reward is
\begin{equation}
R(\tau) = r_{\mathrm{cls}}(\hat y,y) + r_{\mathrm{fmt}}(\tau) + \lambda(t)\, r_{\mathrm{tool}}(\tau),
\label{eq:reward}
\end{equation}
where the tool-specific reward is
\begin{equation}
\begin{aligned}
r_{\mathrm{tool}}(\tau) ={}& r_{\mathrm{correct}}(\tau) + r_{\mathrm{route}}(\tau) \\
& {}- p_{\mathrm{mislead}}(\tau) - p_{\mathrm{call}}(\tau).
\end{aligned}
\label{eq:toolreward}
\end{equation}

Here, the classification reward $r_{\mathrm{cls}}$ rewards correct labels equally on both paths, and the format reward $r_{\mathrm{fmt}}$ constrains the JSON structure of the final answer and the tool-calling protocol. The tool reward $r_{\mathrm{tool}}$ comprises two rewards and two penalties: $r_{\mathrm{correct}}$ rewards calls to tools labeled as corrective for the current sample by $c(x,k)$, with an additional reward when the final answer is correct; $r_{\mathrm{route}}$ uses $a(x,k)$ to reward tool choices applicable to the image content. $p_{\mathrm{mislead}}$ applies when a tool-assisted answer changes a correct Base prediction to an error; and $p_{\mathrm{call}}$ discourages unnecessary calls on Base-correct samples.

All four tool-specific terms share the decay coefficient
\begin{equation}
\lambda(t)=
\begin{cases}
1, & t\leq 50,\\
(200-t)/150, & 50<t<200,\\
0, & t\geq200.
\end{cases}
\label{eq:decay}
\end{equation}
During the first 50 steps, correction and routing rewards encourage useful checks, while the penalties for misleading and unnecessary calls constrain tool use. All four tool-specific terms remain at full coefficient during this stage to help the model establish a tool-assisted strategy. They then decay linearly together under the same coefficient over steps 50--200, after which only the classification and format terms remain. Tools remain available throughout training. The decay coefficient gradually removes tool-specific incentives so that later policy optimization is driven primarily by final classification outcomes.

During optimization, we construct separate classification, tool, and format advantages and assign them according to the stage of generation. Classification advantages apply to both the tool-call and final-answer segments, allowing call decisions and final predictions to receive positive and negative feedback from classification outcomes. Tool advantages are derived from the four tool-specific terms above and apply only to model-generated call instructions, while format advantages apply to the final-answer segment. Tool outputs provide context for subsequent predictions and are excluded from the policy loss over model-generated tokens.


\subsection{Internalization Mechanism}
\label{sec:internalization}

We define internalization as an observable change in behavior: after tool-assisted training, the model corrects previous detection errors from the image alone and retains the gains without receiving tool observations.
The learned inspection strategy selects suspicious regions, assesses evidence, and judges image authenticity. It does not require reproducing a tool's numerical outputs or full functionality. We describe its development in three steps.

First, the SFT warm start makes both paths available for exploration, while tool assistance provides \textbf{learning signals on difficult samples}. Having both paths available allows them to compete during GRPO training and enables the direct path to learn from tool-assisted trajectories.

Second, the shared policy transfers checking behaviors to direct answers. A tool-assisted trajectory involves identifying suspicious regions, invoking a relevant tool, and assessing the returned evidence. The tool supplies intermediate observations, while the model performs the initial inspection and final authenticity judgment. The learning signal therefore concerns both tool-use decisions and the model's ability to recognize anomalies and interpret observations in the context of the image. \textbf{The direct and tool-assisted paths share all parameters}, so a successful tool-assisted answer updates the same policy used for direct answers.
For example, the model first suspects that the text in the image may be abnormal and calls the tool. After the tool flags the anomaly, the model must still assess whether the characters form valid words and whether the anomaly supports a fake label. Similar evidence assessment applies to cues such as keypoints, spatial structure, and semantic relations.
As successful checks appear in direct rollouts, the classification reward reinforces judgments that do not rely on external observations.

Third, \textbf{direct answering prevails as tool incentives decay}. The format reward saturates early in training, and as tool incentives decay, the model's checking strategy becomes stable.
After that, the classification reward becomes the main reward signal that differentiates the two paths.
Once the direct path learns to identify these cues reliably, it can judge directly from the original image and avoid additional noise from tool observations, giving it an advantage in competition between the paths.
As tool calls gradually decrease, subsequent training continues to consolidate direct detection with the classification reward.
Eventually, the policy learns to answer without tool calls, retaining the acquired inspection ability.

The warm start opens the competition between the two paths, shared parameters carry the learning signals to the direct path, and incentive decay finally lets the direct path prevail. Tools serve only as training-time exploration aids, and the inspection ability stays with the model itself.

\section{Experiments}
\label{sec:experiments}

\subsection{Experimental Setup}
\label{sec:setup}

Training data consist of 11k fake and 9k real images sampled from the OpenFake \cite{livernoche2025openfake} training set. Fake images cover 75 generators, and real images come from LAION~\cite{schuhmann2022laion5b} and Pexels~\cite{pexels2026}. Using the frozen Base prediction $b(x)$, the ground-truth label $y$, and corrective labels $c(x,k)$, we divide the examples into five strata: fake examples already answered correctly by Base, real examples already answered correctly by Base, fake false negatives with a corrective tool, fake false negatives without a known corrective tool, and real false positives. During training, we sample across these five strata to balance class labels, Base prediction outcomes, and opportunities for tool-assisted correction. The training set and seven test benchmarks are disjoint at the image level.

Evaluation uses the self-constructed gpt-image-2 benchmark together with six public benchmarks, OpenFake, Chameleon, RealChain, WildAIGC, X-AIGD, and AIGIBench, for 216,675 images in total (Table~\ref{tab:benchmarks}).

\begin{table}[!tb]
\centering
\caption{Evaluation benchmarks. R and F denote real and fake images. Generator overlap is assessed against training.}
\label{tab:benchmarks}
\footnotesize
\setlength{\tabcolsep}{1.5pt}
\resizebox{\linewidth}{!}{%
\begin{tabular}{@{}lccc@{}}
\toprule
Benchmark & Size (R/F) & Fake gen. & Gen. overlap \\
\midrule
OpenFake~\cite{livernoche2025openfake} & 45.7k/45.1k & Sora 2, Veo 3, \ldots{} (20) & None \\
gpt-image-2 & 29.6k/27.8k & gpt-image-2 & None \\
Chameleon~\cite{yan2025aide} & 14.9k/11.2k & MJ, DALL3, \ldots{} (3 fam.) & Partial \\
RealChain~\cite{liu2025realchain} & 7.0k/7.0k & FLUX.1, SD 3.5, \ldots{} & Partial \\
WildAIGC~\cite{yu2026wildaigc} & 0.6k/0.6k & Online AI images & Unknown \\
X-AIGD~\cite{xiao2026xaigd} & 0.7k/8.5k & FLUX.1, SDXL, \ldots{} (13) & Partial \\
AIGIBench~\cite{li2025aigibench} & 9.0k/9.0k & Community and social media & Unknown \\
\bottomrule
\end{tabular}
}
\vspace{-10pt}
\end{table}
 Chameleon, RealChain, and X-AIGD have varying degrees of generator overlap with training and provide complementary multi-source detection evaluations. The 20 OpenFake generators and the gpt-image-2 generator are all absent from our training set. We use these two benchmarks, which account for about 70\% of the evaluation images, to evaluate generalization to unseen generator models.

\begin{table*}[!t]
\centering
\caption{Seven-benchmark comparison. Benchmark scores are balanced accuracies; Real, Fake, and Overall are macro averages, and parentheses show the Overall gain over Base. TIVI uses no tools at inference.  Specialized and VLM-based methods appear above and below the divider, respectively. Best and second-best values are \textbf{bolded} and \underline{underlined}.}
\label{tab:main}
\small
\renewcommand{\arraystretch}{0.89}
\newcommand{\vlmrowstrut}{\rule[-\dimexpr\dp\strutbox*90/100\relax]{0pt}{\dimexpr(\ht\strutbox+\dp\strutbox)*90/100\relax}}
\setlength{\tabcolsep}{0pt}
\resizebox{\textwidth}{!}{%
\begin{tabular}{@{}l@{\hspace{2pt}}ccccccc@{\hspace{2pt}}|@{\hspace{2pt}}ccc@{\hspace{0.5pt}}l@{}}
\toprule
Model & \makebox[36pt]{\scriptsize OpenF.} & \makebox[37pt]{\scriptsize gpt-img-2} & \makebox[37pt]{Cham.} & \makebox[37pt]{RChain} & \makebox[37pt]{Wild} & \makebox[37pt]{X-AIGD} & \makebox[37pt]{AIGIB.} & \makebox[35pt]{Real} & \makebox[35pt]{Fake} & \makebox[35pt]{Overall} & \\
\midrule
\multicolumn{12}{@{}l}{\rule[-3.3pt]{0pt}{11pt}\textbf{\textit{Specialized detectors}}} \\
UnivFD~\cite{ojha2023univfd} & 49.77 & 49.60 & 50.71 & 49.34 & 49.93 & 50.14 & 50.01 & 96.66 & 3.20 & 49.93 & \\
FreqNet~\cite{tan2024freqnet} & 55.68 & 48.20 & 51.94 & 48.16 & 48.47 & 67.34 & 53.17 & 92.60 & 13.96 & 53.28 & \\
SAFE~\cite{li2025safe} & 44.36 & 49.66 & 51.16 & 47.78 & 46.13 & 82.52 & 52.34 & 84.19 & 22.65 & 53.42 & \\
RA-Det~\cite{wang2026radet} & 63.62 & 50.93 & 51.06 & 48.81 & 53.07 & 76.71 & 54.61 & 71.47 & 42.47 & 56.97 & \\
NPR~\cite{tan2024npr} & 60.23 & 46.13 & 53.36 & 45.54 & 41.34 & 86.98 & 55.47 & 70.57 & 40.59 & 55.58 & \\
IAPL~\cite{li2026iapl} & 50.66 & 53.15 & 52.66 & 49.97 & 51.18 & 96.77 & 56.52 & 95.73 & 21.67 & 58.70 & \\
AIDE~\cite{yan2025aide} & 52.90 & 49.59 & 60.81 & 54.09 & 54.71 & \textbf{97.39} & 64.30 & 89.75 & 34.19 & 61.97 & \\
Community Forensics~\cite{park2025communityforensics} & 65.89 & 53.85 & 70.39 & 58.31 & 54.25 & 91.60 & 72.72 & 95.43 & 38.01 & 66.72 & \\
PROBE~\cite{cao2026probe} & 81.97 & 66.41 & 87.29 & 74.22 & 69.55 & 94.57 & 89.94 & 96.37 & 64.75 & 80.56 & \\
OmniAID~\cite{guo2026omniaid} & 80.26 & 69.30 & \underline{93.73} & 78.02 & 62.51 & 87.95 & \textbf{96.12} & 94.97 & 67.29 & 81.13 & \\
MIRROR~\cite{liu2026mirror} & 81.48 & 63.38 & \textbf{94.58} & \underline{80.36} & 66.70 & \underline{97.21} & \underline{94.85} & 95.86 & 69.44 & 82.65 & \\
\midrule
\multicolumn{12}{@{}l}{\rule[-3.3pt]{0pt}{11pt}\textbf{\textit{VLM-based methods}}} \\
\vlmrowstrut FakeShield~\cite{xu2025fakeshield} & 70.53 & 42.80 & 50.15 & 62.66 & 59.22 & 55.81 & 59.60 & 75.27 & 39.23 & 57.25 & \\
\vlmrowstrut Veritas~\cite{tan2026veritas} & 72.36 & 57.37 & 62.07 & 51.97 & 52.39 & 67.64 & 66.93 & 70.34 & 52.73 & 61.53 & \\
\vlmrowstrut BusterX++~\cite{wen2027busterxpp} & 72.69 & 64.33 & 56.04 & 61.09 & 53.07 & 69.31 & 65.68 & 55.43 & 70.92 & 63.17 & \\
\vlmrowstrut SIDA-13B~\cite{huang2025sida} & 81.58 & 68.82 & 71.69 & 73.94 & 57.30 & 75.81 & 75.93 & 71.54 & 72.76 & 72.15 & \\
\vlmrowstrut Ivy-xDetector~\cite{jiang2026ivyfake} & 87.79 & 69.23 & 72.25 & 65.23 & 52.76 & 91.83 & 74.20 & 74.56 & 72.10 & 73.33 & \\
\vlmrowstrut FakeVLM~\cite{wen2025fakevlm} & 84.06 & 72.47 & 67.70 & 72.57 & 59.12 & 85.06 & 64.24 & 59.36 & 84.98 & 72.17 & \\
\vlmrowstrut Qwen3.5-35B-A3B~\cite{qwen2026qwen35} & 84.93 & 80.85 & 81.55 & 74.07 & 64.25 & 82.76 & 89.48 & 96.85 & 62.55 & 79.70 & \\
\vlmrowstrut Qwen3.6-27B~\cite{qwen2026qwen36} & 87.11 & 83.32 & 83.24 & 78.02 & 72.27 & 86.03 & 87.44 & 92.94 & 72.04 & 82.49 & \\
\vlmrowstrut Qwen3.8-27B~\cite{qwen2026qwen38} & 83.67 & 80.13 & 76.84 & 74.44 & 63.04 & 80.67 & 84.12 & \underline{98.30} & 56.82 & 77.56 & \\
\vlmrowstrut InternVL3.5-8B~\cite{wang2025internvl35} & 51.98 & 49.69 & 42.92 & 43.48 & 44.32 & 45.83 & 51.09 & 58.10 & 35.98 & 47.04 & \\
\vlmrowstrut Qwen3.5-4B~\cite{qwen2026qwen35} & 80.04 & 77.95 & 76.33 & 73.82 & 58.60 & 82.40 & 85.89 & \textbf{99.63} & 53.23 & 76.43 & \\
\vlmrowstrut Qwen3.5-27B~\cite{qwen2026qwen35} & 88.54 & 82.92 & 83.67 & 77.30 & 69.58 & 87.50 & 88.35 & 96.38 & 68.72 & 82.55 & \\
\rowcolor{cvprblue!8} \rule[-\dimexpr\dp\strutbox*93/100\relax]{0pt}{\dimexpr(\ht\strutbox+\dp\strutbox)*93/100\relax}InternVL3.5-8B\textbf{-TIVI} & 80.25 & 62.86 & 71.69 & 61.76 & 61.94 & 62.43 & 72.28 & 85.89 & 49.31 & 67.60 & {\fontsize{8.5}{10}\selectfont \textbf{(+20.56)}} \\
\rowcolor{cvprblue!8} \rule[-\dimexpr\dp\strutbox*93/100\relax]{0pt}{\dimexpr(\ht\strutbox+\dp\strutbox)*93/100\relax}Qwen3.5-4B\textbf{-TIVI} & \underline{92.03} & \underline{83.66} & 85.56 & 77.83 & \underline{72.44} & 90.22 & 90.47 & 84.11 & \underline{85.09} & \underline{84.60} & {\fontsize{8.5}{10}\selectfont \textbf{(+8.17)}} \\
\rowcolor{cvprblue!8} \rule[-\dimexpr\dp\strutbox*93/100\relax]{0pt}{\dimexpr(\ht\strutbox+\dp\strutbox)*93/100\relax}Qwen3.5-27B\textbf{-TIVI} & \textbf{94.67} & \textbf{84.43} & 87.89 & \textbf{80.53} & \textbf{74.68} & 92.76 & 91.20 & 88.01 & \textbf{85.17} & \textbf{86.59} & {\fontsize{8.5}{10}\selectfont \textbf{(+4.04)}} \\
\bottomrule
\end{tabular}
}
\vspace{-10pt}
\end{table*}

The fake images in gpt-image-2 come from two public datasets \cite{gpt2wild2026,goku2025dataset}, including user-shared generations from social media and images generated from public prompts, covering people, landscapes, buildings, and other content. Real images are drawn from multiple sources and matched as closely as possible to the fake set in content categories and sample counts, reducing the influence of content-distribution differences on detection results. Most real and fake images have original pixel counts between $512^2$ and $2048^2$.

We compare TIVI with specialized detectors and VLM-based methods using official public weights. Existing detectors follow their official evaluation protocols, with a threshold of 0.5 for score-based methods. VLM answers are sensitive to question phrasing. Changing only the direction of a question can shift some models' accuracy by several percentage points. We evaluate each image independently using two fixed, semantically opposite questions and average the resulting metrics to reduce phrasing bias. This protocol is used for general-purpose VLMs without detection-specific protocols, including Qwen, InternVL, and TIVI. Balanced accuracy (B.Acc) averages real- and fake-class accuracy. Overall is the average B.Acc across the seven benchmarks. Data composition and evaluation settings are detailed in Supp.

\subsection{Main Results}
\label{sec:results}

Table~\ref{tab:main} summarizes the results on the seven benchmarks. TIVI outperforms the corresponding Qwen3.5 Base models at both 4B and 27B scales on all seven benchmarks, reaching macro-averaged balanced accuracies of 84.60\% and 86.59\%, respectively. The 27B and 4B TIVI models achieve the highest and second-highest Overall scores, respectively, outperforming all compared detectors and VLMs. Gains at both scales mainly come from fewer missed fake images. TIVI also improves performance when transferred to InternVL3.5-8B.

On OpenFake and gpt-image-2, whose generators are absent from training, TIVI outperforms the corresponding Base models and the specialized detectors in Table~\ref{tab:main}. MIRROR, OmniAID, and PROBE perform well on images from earlier generators, but all score below 70\% on gpt-image-2. Artifacts learned from earlier generators may no longer appear in images from newer ones, whose flaws can be more subtle and require reasoning about object structure and semantic relations. In contrast, both TIVI scales exceed 83\%, showing that the gains from tool-guided training persist on these unseen-generator benchmarks. JPEG robustness results in Supp. show that most specialized detectors degrade sharply while TIVI remains stable.

\subsection{Ablation Studies}
\label{sec:ablation}

All ablations use Qwen3.5-4B. Table~\ref{tab:ablation} compares direct tool access, the SFT warm start, and GRPO configurations to examine tool observations, tool-specific rewards and penalties, and incentive decay.

\begin{table}[t]
\centering
\caption{Ablations. Benchmark order follows Table~\ref{tab:main}. The divider separates tool-free and tool-enabled settings.}
\label{tab:ablation}
\footnotesize
\renewcommand{\arraystretch}{0.95}
\setlength{\tabcolsep}{1.5pt}
\resizebox{\linewidth}{!}{%
\begin{tabular}{@{}lcc@{}}
\toprule
Configuration & Per benchmark & Overall \\
\midrule
Qwen3.5-4B-Base & 80\,/\,78\,/\,76\,/\,74\,/\,59\,/\,82\,/\,86 & 76.4 \\
GRPO-binary & 82\,/\,79\,/\,77\,/\,74\,/\,65\,/\,81\,/\,86 & 77.7 \\
GRPO-stratified & 87\,/\,79\,/\,76\,/\,75\,/\,67\,/\,80\,/\,87 & 78.6 \\
GRPO-textual & 86\,/\,81\,/\,79\,/\,76\,/\,70\,/\,83\,/\,87 & 80.3 \\
\midrule
Base + tools (untrained) & 67\,/\,56\,/\,65\,/\,64\,/\,60\,/\,95\,/\,80 & 69.6 \\
SFT & 82\,/\,76\,/\,72\,/\,70\,/\,60\,/\,81\,/\,83 & 74.9 \\
GRPO + Tool Observations & 85\,/\,81\,/\,79\,/\,75\,/\,70\,/\,80\,/\,87 & 79.6 \\
GRPO + Tool Incentives & 92\,/\,76\,/\,80\,/\,75\,/\,70\,/\,92\,/\,89 & 82.0 \\
GRPO + Decaying Tool Incentives & 92\,/\,84\,/\,86\,/\,78\,/\,72\,/\,90\,/\,90 & \textbf{84.6} \\
\bottomrule
\end{tabular}
}
\vspace{-10pt}
\end{table}

\textbf{Base and tool-free GRPO.} Base achieves 76.4\% macro-averaged balanced accuracy. The following three GRPO configurations start from Base without tools. GRPO-binary rewards final-label correctness and reaches 77.7\%; GRPO-stratified adjusts rewards according to Base correctness and reaches 78.6\%. GRPO-textual uses a prompt distilled from tool-assisted inspection experience to guide direct image inspection and reaches 80.3\%. These results show that reward design or explicit inspection prompts can improve detection without tools.

\textbf{Tool access and the SFT warm start.} Giving Base access to six tools without additional training reduces macro-averaged balanced accuracy to 69.6\%. The model calls tools on almost every input, averaging about three calls per response. Tool assistance improves results on X-AIGD but reduces performance on most of the other benchmarks. The benefit of observations varies with image content and test distribution, and selective tool use and assessment of observations must be learned.

SFT uses a tool-enabled setting with mixed direct and tool-assisted trajectories and reaches 74.9\%, slightly below Base. It equips the shared policy with both response paths and the corresponding output formats, but this stage alone does not improve detection performance.

\textbf{Tool observations and tool-specific rewards.} GRPO + Tool Observations enables real tool calls during training but uses only the classification reward, reaching 79.6\%. With the classification reward alone, the model still struggles to make full use of tool observations. Adding correction and routing rewards, together with penalties for misleading and unnecessary calls, raises accuracy to 82.0\% in GRPO + Tool Incentives. Compared with tool access under the classification reward alone, these terms provide more targeted training signals for tool calls and the use of observations.

\begin{figure}[!tb]
\centering
\includegraphics[width=\columnwidth]{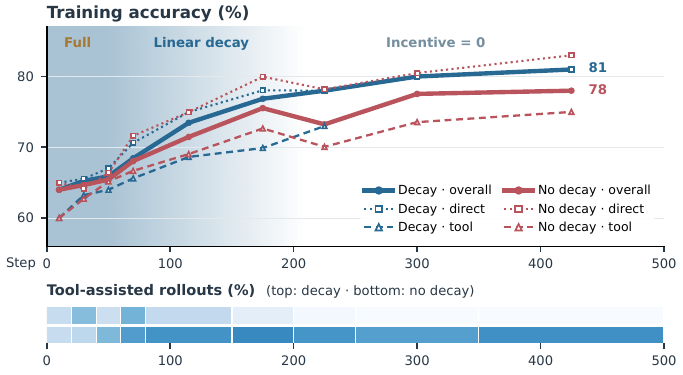}
\caption{Changes in training accuracy and the proportion of tool-assisted rollouts under constant and decaying tool incentives.}
\vspace{-10pt}
\label{fig:dynamics}
\end{figure}

\textbf{Tool incentive decay.} GRPO + Tool Incentives keeps tool incentives constant, while GRPO + Decaying Tool Incentives (TIVI) gradually removes them. Adding decay increases macro-averaged balanced accuracy from 82.0\% to 84.6\%. The cues revealed by tools come from the original image, so the model can in principle learn to inspect them directly. Tool observations can be noisy, and continued reliance on them may interfere with the final judgment. Gradually removing tool incentives shifts later training toward directly identifying and interpreting these cues. In Figure~\ref{fig:dynamics}, overall accuracy is the weighted average of the two paths, using their respective rollout proportions. With decaying incentives, tool use falls to zero, the tool-path curve ends, and overall accuracy coincides with direct accuracy. With constant incentives, tool-assisted rollouts dominate the middle and later stages, and their lower accuracy pulls down the weighted overall accuracy despite higher direct accuracy.

Overall, stratified rewards and explicit inspection guidance improve tool-free training. With tools available, tool-specific rewards and penalties further guide their use, while incentive decay helps consolidate direct judgment. Together, these designs enable TIVI to use training-time tool observations to improve tool-free detection.

\subsection{Zero-Tool Behavior Analysis}
\label{sec:behavior}

We examine whether the model can correct Base errors without tools and whether its learned inspection abilities transfer to other tasks.

\textbf{Correction on Base errors.} Following the offline probes in Section~\ref{sec:tools-probing}, we divide fake image--question pairs misclassified by Base into two groups. A pair is tool-corrected if at least one attempted single-tool strategy helps Base answer correctly, and tool-uncorrected if none of the attempted strategies with the six tools corrects Base. The test groups contain 45k and 42k pairs, respectively.

Table~\ref{tab:condcorrect} reports direct-answer accuracy for each group. The training columns report the accuracy of TIVI's direct-path rollouts within each group during training. The test columns report tool-free greedy evaluation for each configuration.

\begin{table}[!htb]
\centering
\caption{Direct-answer accuracy (\%) on Base-blind groups. GRPO configurations correspond to those in Section~\ref{sec:ablation}.}
\label{tab:condcorrect}
\footnotesize
\setlength{\tabcolsep}{1.2pt}
\resizebox{\linewidth}{!}{%
\begin{tabular}{@{}lccc@{\hspace{3pt}}*{4}{@{}c@{}}}
\toprule
& \multicolumn{3}{c}{Train: TIVI} & \multicolumn{4}{@{\hspace{3pt}}c}{Test: direct} \\
\cmidrule(r{2pt}){2-4}\cmidrule(l{2pt}){5-8}
Group & \makebox[17pt]{Early} & \makebox[17pt]{Mid} & \makebox[17pt]{Late} & \makebox[30pt]{Binary} & \makebox[30pt]{Strat.} & \makebox[30pt]{Textual} & \makebox[30pt]{TIVI} \\
\midrule
Tool-corrected & 19.0 & 32.2 & 67.0 & 34.2 & 64.5 & 53.8 & \textbf{85.4} \\
Tool-uncorrected & 1.1 & 10.0 & 40.6 & 10.7 & 36.0 & 13.6 & \textbf{59.2} \\
\bottomrule
\end{tabular}
}
\vspace{-10pt}
\end{table}

During training, direct-answer accuracy rises in both groups, from 19.0\% early to 67.0\% late for the tool-corrected group and from 1.1\% to 40.6\% for the tool-uncorrected group. On the test set, GRPO-stratified reaches 36.0\% on the tool-uncorrected group, compared with 10.7\% for GRPO-binary, suggesting that stratified rewards help the model learn from these difficult examples. TIVI outperforms the GRPO baselines in both groups, reaching 85.4\% and 59.2\%, respectively. Thus, the gains extend beyond cases where tool-assisted correction was observed to cases not corrected by the attempted single-tool strategies.

\begin{figure}[t]
\centering
\includegraphics[width=\columnwidth]{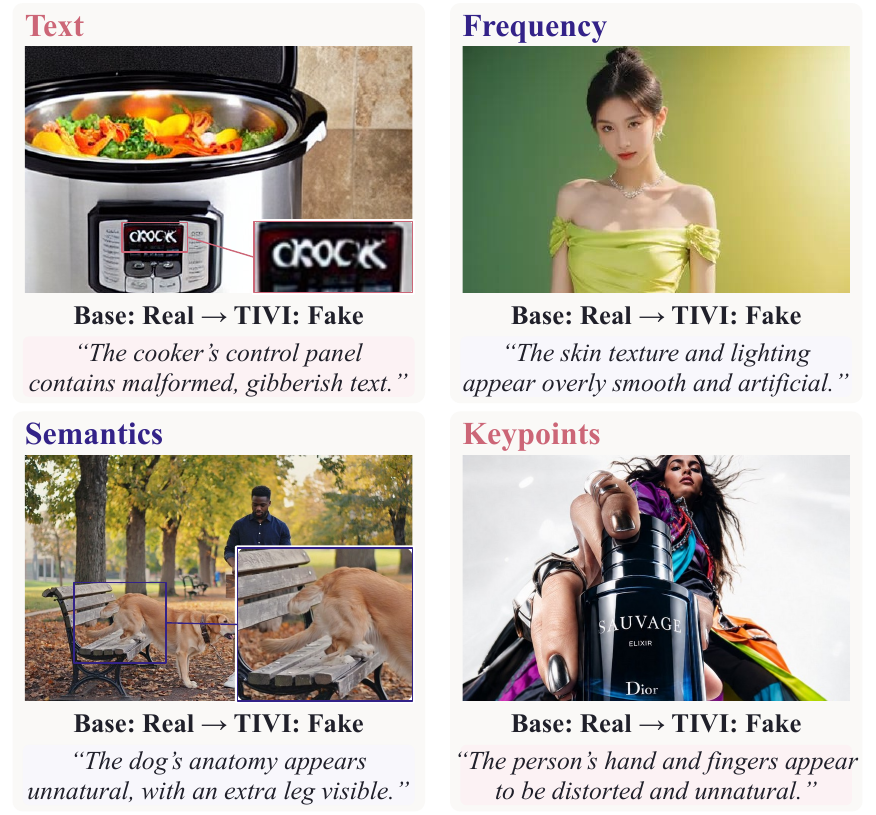}
\caption{Four corrections made without tool calls.}
\vspace{-10pt}
\label{fig:internalization}
\end{figure}

\textbf{Tool-free correction examples.} Figure~\ref{fig:internalization} shows four cases where Base predicts real and TIVI correctly predicts fake. TIVI's responses discuss cues related to text, frequency, semantics, and keypoints, including garbled characters on a control panel. These examples illustrate how the model uses the image to reach a judgment without tool observations.

\textbf{Inspection beyond detection.} We use two probes to test whether inspection abilities transfer beyond real-or-fake classification. Neither probe provides tools or asks for an authenticity judgment.

For text inspection, we sample 4,000 images containing normal or anomalous text from TextPecker-1.5M~\cite{zhu2026textpecker} and ask whether the text contains structural or glyph errors. TIVI reaches 62.1\% accuracy, compared with 55.9\% for Base.

For human-structure inspection, we sample 4,000 portraits from AbHuman~\cite{fang2024humanrefiner}, including 2,000 with head, torso, arm, or hand anomalies and 2,000 without anomalies. The model judges whether the person has anatomical anomalies. TIVI reaches 60.3\% accuracy versus 52.8\% for Base, with improved anomaly recall across all four body parts. These results indicate that the gains from tool-guided training also appear on these two separate inspection tasks.

\section{Conclusion}
\label{sec:conclusion}

We presented TIVI, a training framework that uses tool observations to strengthen VLMs' independent visual inspection and improve detection of images from unseen generators. Offline probing identifies tools with corrective potential. Dual-path GRPO trains direct and tool-assisted responses under a shared policy, while decaying tool incentives helps consolidate direct inspection and judgment. Across seven benchmarks, TIVI improves detection across base models, raising Qwen3.5-4B's macro-averaged balanced accuracy from 76.43\% to 84.60\%. The larger Qwen3.5-27B and InternVL3.5-8B from a different model family also improve. The model also corrects errors unresolved by the attempted single-tool strategies and improves on text and human-structure inspection probes. These results show that tool observations can guide training-time exploration and support independent detection at inference. Future work will explore broader visual domains and tools.

\par
{
    \small
    \setlength{\bibsep}{0.45pt}
    \bibliographystyle{ieeenat_fullname}
    \balance
    \bibliography{main}
}

\end{document}